\documentclass[a4paper]{article}
\usepackage[margin=2cm]{geometry}

\usepackage[english]{babel}
\usepackage[utf8]{inputenc}
\usepackage[T1]{fontenc}

\usepackage{libertinus}
\usepackage{libertinust1math}

\usepackage{amssymb,amsmath}
\usepackage{amsthm}
\usepackage{mathbbol}

\input m.symbols.tex

\usepackage{enumitem}
\newlist{lemparts}{enumerate}{1}
\setlist[lemparts]{label=(\roman*), ref=(\roman*), leftmargin=*}
\newlist{assumptions}{enumerate}{1}
\setlist[assumptions]{label=(A\arabic*), ref=(A\arabic*), leftmargin=*}
\newcommand{\lemref}[2]{\cref{#1}\ref{#2}}  

\usepackage[colorlinks=true, allcolors=blue]{hyperref}
\usepackage[authoryear]{natbib}

\usepackage[capitalize]{cleveref}
\crefname{equation}{}{}
\crefname{Equation}{Equation}{Equations}

\newcommand{\tageqn}{\stepcounter{equation}\tag{\theequation}}

\title{Sufficient Conditions for the Identifiability\\ of Exponential-Family Recognition-Parametrised Models}
\author{Maneesh Sahani\\[2ex]
  Gatsby Computational Neuroscience Unit\\
  University College London\\[2ex]
\texttt{maneesh@gatsby.ucl.ac.uk}}
\date{30 December, 2026}

\newtheorem{theorem}{Theorem}
\newtheorem{lemma}[theorem]{Lemma}
\newtheorem{corollary}[theorem]{Corollary}
\newtheorem{proposition}[theorem]{Proposition}
\newtheoremstyle{customremark}
  {}{}                                                  
  {\normalfont}                                         
  {}                                                    
  {\bfseries}                                           
  {.}{0.5em}                                           
  {\thmname{#1}\thmnumber{ #2}\thmnote{ (\itshape #3)}} 
\theoremstyle{customremark}
\newtheorem{remark}[theorem]{Remark}

\def\x{\vec{x}}
\newcommand\xj[1][j]{\x_{#1}}
\def\z{\vec{z}}
\newcommand\zk[1][k]{\vec{z}_{#1}}

\def\setS{\set{S}}
\def\setV{\set{V}}
\def\setSstar{\set{S}^{\star}}
\def\setX{\set{X}}
\def\setEta{\mathcal{H}}

\providecommand\nn[1][n]{^{(#1)}}

\newcommand\pthetaz{\ensuremath{p_{0}}}
\newcommand\petaz[1][]{\ensuremath{p_{\eta_0#1}}}  
\newcommand\fzxj[1][j]{\ensuremath{f_{#1}}}
\newcommand\fzj[1][j]{\ensuremath{F_{#1}}}
\newcommand\tFzj[1][j]{\ensuremath{\tilde{F}_{#1}}}

\newcommand\pxlim{p}

\newcommand\XX{\ensuremath{\mathbb{X}}}
\newcommand\XXn[1][n]{\ensuremath{\vec{X}\nn[#1]}}

\renewcommand\Pr{\mathsf{P}}    

\newcommand\etaxj[1][j]{\ensuremath{\eta_{#1}(\x_{#1})}}
\newcommand\etapxj[1][j]{\ensuremath{\eta'_{#1}(\x_{#1})}}
\newcommand\etaj[1][j]{\ensuremath{\eta_{#1}}}
\newcommand\etapj[1][j]{\ensuremath{\eta'_{#1}}}
\newcommand\etanotj[1][j]{\ensuremath{\eta_{\neg #1}}}
\newcommand\etapnotj[1][j]{\ensuremath{\eta'_{\neg #1}}}
\newcommand\setEtanotj[1][j]{\ensuremath{\setEta_{\neg #1}}}
\newcommand\setEtapnotj[1][j]{\ensuremath{\setEta'_{\neg #1}}}

\DeclareMathOperator*{\dom}{dom}
\DeclareMathOperator*{\interior}{int}
\DeclareMathOperator*{\detrm}{det} 

\newcommand\Xnotj[1][j]{\X_{\neg #1}}

\def\X{\ensuremath{\vec{X}}}
\def\Z{\ensuremath{\vec{Z}}}
  
\def\TZ{\ensuremath{t}(\Z)}                

\def\pxempj{p_{N}}

\begin{document}

\maketitle

\begin{abstract}

  For animals and other agents that experience their environments only through their senses, the
  most relevant properties of the world are rarely directly measurable.  Instead, they must be
  discovered and tracked from sensory inputs.  Statistically, the objects of interest are therefore
  latent variables, recoverable only through their influence on the direct observations.  Thus, the
  question of whether or not they can be discovered reliably is tightly related to that of
  statistical identifiability, a property that has been challenging to demonstrate in complex
  nonlinear models without strong parametric assumptions.
  This note establishes broad conditions under which latent variables can be identified from their
  influence on multiple observations, when the statistical model is recognition-parametrised; that
  is, when the model is defined by parametrised conditionals on the latent given individual
  observations, rather than through the generative conditionals.
  Specifically, suppose that a latent variable is reflected in at least three conditionally
  independent observations; that the recognition distributions lie in a common finite-dimensional
  exponential family; and that each observation is informative enough to move the recognition
  parameters over an open set. Then the latent is identifiable up to a natural affine equivalence of
  the family, with the dimensionality and form of that family themselves determined by the data. The
  dependence of the recognition parameters on each observation may be an arbitrary continuous
  function, and no constraint is placed on variability in the observations that is independent of
  the latent, such as noise.
  The result adds to the mathematical foundations needed to understand how the structure of the
  world may be learnt from sparse and noisy sensory observations.
  
\end{abstract}

\section{Introduction}

Probabilistic latent variable models \citep{everitt:1984, bartholomew+al:2011} are used widely in
statistics, machine learning and the sciences.
Such models seek to describe the distribution of one or more observed variables, $\X = \{\xj[1]
\dots \xj[J]\}$ in terms of their dependence on one or more unobserved $\Z = \{\zk[1] \dots
\zk[K]\}$.  Thus, the model is most often specified in terms of a parametric marginal prior latent
distribution $\pr{\Z}$, coupled to a parametric observation conditional $\pr{\X|\Z}$ (the latter
sometimes replaced by a deterministic function).

\subsection{Latent modelling objectives}

The introduction of the latents $\Z$ in the model may serve one of three quite different purposes.

If the ultimate goal is simply estimation of the marginal $\pr{\X}$, then it may just be a matter of
convenience in model design.  A two-stage generative process may allow a complex marginal on the
observations to be built from simple components, or it may provide access to a wider class of
learning (or parameter estimation) approaches, such as expectation-maximisation
\citep{dempster+al:1977}.
Classical statistical latent variable models are often used in this way: for instance a Gaussian
mixture model used for density estimation \citep[e.g.\ as a prior over natural image
  patches;][]{zoran+weiss:2011:iccv}.  Modern deep generative models such as generative adversarial
networks \citep[GANs;][]{goodfellow+al:2014:gan}, denoising diffusion models
\citep{sohl-dickstein+al:2015:icml, ho+al:2020:neurips}, and some uses of variational autoencoder
\citep[VAEs;][]{kingma+welling:2014:iclr, rezende+al:2014:icml} also exploit their latent variable
structure to characterise complex data distributions, and to provide a mechanism for generative
sampling.
In all cases, the latent variables are not assumed to reflect any true data-generating process, and
their values need not be of any intrinsic interest.

A second role for latents is to provide a condensed representation of high-dimensional data through
the learnt $\pr{\Z|\X}$, ideally one that carries information about the meaningful content in the
observations (discounting any contributory processes deemed to be noise or nuisance) and that
renders this information in a form convenient for subsequent processing.
Classical models such as (probabilistic) principal components analysis
\citep{tipping+bishop:1999, roweis:1998} or factor analysis \citep{bartholomew+al:2011} are
often used in this way.
It has also been an historical focus of unsupervised deep learning \citep{bengio+al:2013:tpami}:
with models such as (restricted) Boltzmann machines \citep{ackley+al:1985:boltzmann,
  smolensky:1986:rbm, hinton:2002, hinton+salakhutdinov:2006:science}, sigmoid belief nets
\citep{neal:1992:artint} and Helmholtz machines \citep{dayan+al:1995:helmholtz, hinton+al:1995}, and
many applications of VAEs \citep[e.g.][]{kingma+al:2014:nips}.  Related goals are pursued without a
probabilistic model by contrastive (\citealt{oord+al:2018, chen+al:2020:icml}; but see
\citealt{aitchison+ganev:2024:tmlr}) and joint-embedding predictive \citep{lecun:2022:openreview,
  assran+al:2023:cvpr} methods, which learn an encoder directly, specifying neither $\pr{\X|\Z}$ nor
a prior.

In the third context the latents are themselves the object of interest, the goal being to isolate
real phenomena that are observed indirectly.  Examples include mixture models used for clustering
\citep{mclachlan+peel:2000, fraley+raftery:2002}; blind source separation
\citep{jutten+herault:1991, bell+sejnowski:1995} and independent components analysis
\citep[ICA;][]{comon:1994, hyvarinen+al:2001:book}; feature disentangling
\citep{higgins+al:2017:iclr, locatello+al:2019:icml, hyvarinen+al:2023:patterns}; causal
representation learning, where latents are intended to be high-level causal variables
\citep{scholkopf+al:2021:procieee}; and scientific settings, where the latents stand for physical or
physiological state, such as ancestral population membership in genetics
\citep{pritchard+al:2000:genetics}, the location and behavioural state of a tracked animal
\citep{patterson+al:2008:tree} or agent \citep{hromadka+al:2026:icml}, or the dynamics of a neural
population \citep{yu+al:2006:nips,macke+al:2011:nips,duncker+sahani:2021:conb}.

The distinction between these three views lies in the interpretation of the model rather than its
class.  The same mixture model may be fit for density estimation or for clustering
\citep{fraley+raftery:2002}; factor analysis was introduced to isolate a latent of intrinsic
interest \citep{spearman:1904} but is as often a device for dimensionality reduction
\citep{roweis+ghahramani:1999};  and a variational autoencoder may be trained for its marginal
\citep{kingma+welling:2014:iclr}, for the representation it induces \citep{kingma+al:2014:nips}, or
in the hope of recovering interpretable factors \citep{higgins+al:2017:iclr}.

\subsection{Identifiability}

Where the latent variables are themselves of interest, identifiability becomes a central question.
Data, however plentiful, supply evidence only about the marginal distribution $\pr{\X}$.  If the
learnt latents are to be meaningful, that marginal alone must be sufficient to determine key
properties of the full model joint $\pr{\X,\Z}$, and thus to specify latent beliefs based on
observations $\pr{\Z|\X}$.
In practice, the joint is never determined completely; any model class admits reparametrisations of
the latent---permutations, rescalings, affine or componentwise bijective maps, and others---that
leave the observation marginal unchanged, and so cannot be resolved by data.  Identifiability is
thus always with respect to an equivalence class under such transformations.
For the second objective described above, the demands on latent equivalence are weaker and
use-dependent: a representation need only be determined up to transformations that subsequent
processing can absorb.
However, for the third, identifiability is the property that gives the latents meaning.
In this case, the most useful latent model classes are those that encompass the greatest range of
possible joints, while leaving the narrowest class of equivalent latent parametrisations once the
observation marginal is fixed; ideally allowing only residual transformations that leave the
interpretation of the latents materially unaffected.

Identifiability is a property of the model class.  It is necessary, but not always sufficient, to
guarantee that meaningful latents can actually be recovered from a finite data set.
Estimation raises further issues: a finite sample does not determine the marginal; the likelihood
may be intractable, so that consistent estimators are unavailable or must be replaced by bounds;
optimisation may stall at local optima; and the true data distribution may lie outside the model
class, so that the parameters recovered depend on the sense in which the model is fit.
These practical issues are significant but, in keeping with the identifiability literature reviewed
next, are not addressed here.

\subsection{Existing results}

Unsurprisingly, knowledge of $\pr{\X}$ alone cannot determine the joint $\pr{\X, \Z}$ without added
structural constraints on the joint model.  Identifiability results aim to establish specific
structural model classes for which knowledge of $\pr{\X}$ constrains the latent components,
generally up to natural symmetries of the latent prior.

Many classical results depend on strong parametric assumptions about both $\pr{\Z}$ and $\pr{\X |
  \Z}$.

One group concerns mixture models, with univariate (often categorical) $\pr{\Z}$ and defined
parametric choices for $\pr{\X|\Z}$.  The natural equivalence class here is permutation of the
latent values.
With this degeneracy, identifiability holds for arbitrary mixtures of one-parameter additively
closed families \citep{teicher:1961}, and for exactly those finite mixtures where the component
family is linearly independent over the reals \citep{yakowitz+spragins:1968}; the latter case
encompasses the common finite mixture of multivariate Gaussians with general means and covariances,
as well as the product of mixture-identifiable univariate distributions (\citealt{teicher:1967}; see
also the discussion of multiview models below).

For multivariate continuous latents, classical identifiability relies on a linear relationship
between latent and observation. For factor analysis, the linear relationship applies to the means of
conditionally independent Gaussian observed variables (equivalently, to the mean vector of a
multivariate Gaussian observation with diagonal covariance), while the latent prior is standard
normal.  In this case, a sufficiently small latent dimensionality relative to the number of observed
variables (along with a rank condition on the linear map) ensures that the conditional variances
(``uniquenesses'') are identifiable, along with the linear map (``loading matrix'') up to an
orthogonal transformation of the latent space \citep{anderson+rubin:1956}.

Modifying the latent prior to a general factorial distribution yields (linear) independent
components analysis, typically analysed for noiseless observations that reflect linear combinations
of the latent ``sources'' \citep{comon:1994}.  Here, the linear map (``mixing matrix'') is
identifiable up to column permutation and scaling provided all the source priors are non-Gaussian,
even with $\dim(\z) > \dim(\x)$ \citep{eriksson+koivunen:2004}.  Recovery of the latent values and
distributions (again, up to permutation and scaling) requires the mixing matrix to have full column
rank, excluding the overcomplete case; although, in this case identifiability holds even if one
source is normal \citep{comon:1994, eriksson+koivunen:2004}.

Models that allow more general nonlinear links between latents and observations are not identifiable
based on structure in the latent prior alone.  Thus, independent sources mixed by an unconstrained
nonlinear map (``nonlinear ICA'') cannot be unmixed reliably \citep{hyvarinen+pajunen:1999}, nor can
the latents of deep generative models be disentangled under any prior
\citep{locatello+al:2019:icml}, without further constraints on the observation model.

One approach restricts the parametric functional mapping from $\Z$ to $\X$ (sometimes allowing
homogeneous additive noise), albeit less severely than to a fixed linear map.  Examples include
piecewise-affine mapping \citep[combined with mixture prior,][]{kivva+al:2022:neurips}; sparse
mappings with each observation depending on only a subset of marginally independent latents either
globally \citep[including ``anchor'' observations for each latent with exclusive
  dependence;][]{moran+al:2022:tmlr}, or, more weakly, locally through orthogonality of the columns
of the mapping Jacobian \citep[which excludes some, but not all, spurious
  solutions;][]{gresele+al:2021:neurips}.

Related to the sparsity assumption are models that gain identifiability by combining latent
structure with either an auxiliary observed variable or more than one independent view of the same
or related latents.  Many are based on an ICA-like model with no observation noise and source
distributions that vary with the auxiliary variable \citep{hyvarinen+al:2019:aistats}, for example
factorial sources with temporal non-stationarity \citep{hyvarinen+morioka:2016:nips,
  halva+hyvarinen:2020:uai}; identifiability is then established up to a component-wise bijection.
Placing a factorial exponential-family distribution on the latent, again conditioned on an auxiliary
variable, permits identifiability with homogeneous additive noise after injective mixing
\citep{khemakhem+al:2020:aistats}, now up to affine transformations of the exponential family
sufficient statistics.

Identifiability can also be ensured by observation of multiple independent views of structured
latents.  Independent sources observed through different invertible nonlinear mixing functions,
one noiseless and the others corrupted by view-specific noise, can be identified up to
component-wise bijection \citep{gresele+al:2020:uai}.  Alternatively, related latents may be observed through the
same mixing function: for example stationary factorial sources at different times
\citep{hyvarinen+morioka:2017:aistats}; different subsets of the latents
\citep{locatello+al:2020:icml}; or the results of a dense, smooth perturbation in latent space
\citep{zimmermann+al:2021:icml}.

In almost all of the above nonlinear-ICA-adjacent models, the observation is a deterministic
injective (often diffeomorphic) function of the latent, so that the latent is in principle
recoverable from a single observation; identifiability then depends on the ability to determine this
function.  Where noise is allowed it is additive and of known or independent structure
\citep[e.g.][]{khemakhem+al:2020:aistats, kivva+al:2022:neurips}, or handled by deconvolution
arguments \citep{halva+al:2021:neurips}.  The multi-view results are often linked to contrastive or
discriminative learning, rather than being likelihood-based, and identify the shared latent up to a
(sometimes block-wise) bijection.

Finally, returning to the case of finite mixtures, \citet{hall+zhou:2003} consider a two-component
mixture of products of arbitrary nonparametric univariate distributions, and show it is not
identifiable from one observed variable, needs additional assumptions with two, and is identifiable
under mild regularity with three or more; a result extended to more components by
\citet{hall+al:2005}.
These results can be understood as an application of Kruskal's theorem on the uniqueness of
three-way tensor decompositions \citep{kruskal:1977}, which provides sufficient conditions for the
identifiability of latent class models with at least three conditionally independent
observations \citep{allman+al:2009}, as well as a range of mixture and hidden-Markov models.  While
naturally formulated in terms of categorical observations (for which the joint probability table is
a $J$-way array), the same approach extends to continuous variables via a discretising transform,
such as binning: the conditions ensuring sufficient informativeness are then expressed in terms of
the so-called ``Kruskal-rank'' of the conditional probability tables.

\subsection{New results}

This note extends the class of identifiable models with flexible nonlinear linkage between latents
and observations to include arbitrary exponential-family latent models with three or more
conditionally independent observations.  It does so by demonstrating sufficient conditions for the
identifiability of an exponential-family recognition-parametrised model
\citep[RPM;][]{walker+al:2023:aistats}.

The RPM captures the correspondence between $J$ observed variables through a shared latent, but does
not parametrise the generative conditionals $\pr{\X|\Z}$.  Instead, as the name suggests, the
parameters define recognition models: distributions over the latent $\Z$ given each observation
$\xj$.  The joint is built from these, the data-defined marginals, and the latent prior.  A
consequence of this parametrisation is that it is possible to specify a model in which both prior
$\pr{\Z}$ and recognition distributions live in the same (minimal) exponential family, while
retaining a flexible nonlinear dependence on the observations.  The recognition models are then
parametrised by mappings $\etaxj$ from observations to the natural parameters of the corresponding
exponential family distribution.  As \citet{walker+al:2023:aistats} show, the model defines a proper
joint likelihood on any data set.  Thus, identifiability reduces to the classical question of
whether the marginal on $\X$ determines the parameters.

We show that with $J \ge 3$, and open recognition maps into the interior of the exponential-family
natural parameter domain, two exponential-family RPMs with the same $\pr{\X}$ have affinely
equivalent log-normalisers, with both the recognition natural parameters $\etaxj$ and prior
parameter identified up to a single affine map.  A related affine equivalence applies to the
sufficient statistics of the latents in distribution.  For the special case of Gaussian latents this
reduces to an invertible affine transformation of the latent, and to an orthogonal one when the
prior is fixed.

An earlier specialisation of this result to Gaussian latents was used by
\citet{hromadka+al:2026:icml} to demonstrate linear identifiability of the latent state within a
recognition-parametrised Gaussian state-space model.

\section{Recognition Parametrised Models}\label{sec:RPM}

A Recognition Parametrised Model (RPM) is a semiparametric probabilistic model defined relative to
an empirical data-derived product base measure \citep{walker+al:2023:aistats}.
Let $\X = \{\xj[1] \dots \xj[J]\}$ be a set of observed variables, taking on the measured values
$\XXn = \{\xj[1]\nn, \dots, \xj[J]\nn\}$ for $n = 1\dots N$ (we will represent all $N$ observations
by $\XX$), and let $\Z = \{\zk[1] \dots \zk[K]\}$ be a set of latent variables.  Each $\xj$ or $\zk$
may itself be a multivariate object.
We assume here that every $\xj$ ranges over a suitable topological space $\setX_j$ (for instance a subset of a Euclidean space).
Following the implicit choice of \citet{walker+al:2023:aistats}, we represent probability distributions
using (generalised) density functions, so that, for example, atomic distributions can be written as
sums of delta functions.

The RPM of \citet{walker+al:2023:aistats} defines a complete-data joint probability by combining the
following terms: (1) a parametric marginal distribution on the latents, $\pthetaz(\Z)$; (2) $J$
parametrised \textit{recognition models} $\fzxj(\Z|\xj)$ which define normalised distributional
factors on the latents that vary with each observed value; and (3) data-defined observation marginal
distributions $\pxempj(\xj)$.
\begin{equation}\label{eq:rpm-conditional-factored}
  \pr{\X, \Z}
    = \pthetaz(\Z)  \prod_{j=1}^J \frac{\fzxj(\Z | \xj)}{\fzj(\Z)} \pxempj(\xj)
    \text{ with }
    \fzj(\Z) = \intdx[d\xj] \pxempj(\xj) \fzxj(\Z | \xj) \,.
\end{equation}
The ratio $\fzxj(\Z|\xj)/\fzj(\Z)$ is required to be well-defined for all $\xj$: any singular factor
in the recognition distributions must appear in both numerator and denominator and so cancel (more
precisely, the ratio is to be interpreted as a Radon-Nikodym derivative).

It is common to adopt the empirical atomic measures $\pxempj(\xj) = \frac 1N \sum_{n=1}^N \delta(\xj
- \xj\nn)$ for the data-defined observation marginals
\citep[see][]{walker+al:2023:aistats,hromadka+al:2026:icml,fox+al:2026:probml,rosinski+al:2026:neurips},
although other non-parametric estimators that approach the true marginal as $N\to\infty$ are also
valid in principle.

As for many latent variable models, a suitable objective for learning the RPM parameters is the data
likelihood $\pr{\XX} = \prod_n \intdx[d\Z] \pr{\XXn, \Z}$.
\citet{walker+al:2023:aistats} derive variational optimisation strategies for the choice of atomic
$\pxempj(\xj)$ that approach the exact maximum-likelihood values when the model is well specified,
and otherwise maximise a lower bound on the likelihood.
Here, we consider the limiting (``infinite data'') case in which each data-defined marginal
$\pxempj$ is replaced by the true marginal distribution of the corresponding observed variable,
which we write $\pxlim(\xj)$.

Whenever $\fzj(\Z) = \pthetaz(\Z)$ for every $j$, the observation marginals of the RPM coincide with
the corresponding data marginals, $\pr\xj=\pxlim(\xj)$, and the recognition factors coincide with
the corresponding single-observation posteriors. Under the exponential-family and regularity
assumptions introduced below, equality of the observation marginals is also sufficient to ensure
this condition. In particular, it holds whenever the RPM reproduces the true observation joint
$\pxlim(\X)$.

\subsection{Exponential-Family RPMs}

In an RPM, each of the parametric recognition models $\fzxj(\Z|\xj)$ defines a family of
distributions on $\Z$, and a mapping from $\xj$ into the parameter space of this family.
If all these distributions have densities with respect to a common measure, expressed through the
non-negative generalised function $\chi$, and the logarithms of these densities lie within a
finite-dimensional linear space $\mathcal T$ of functions of $\Z$, then the corresponding family has
exponential form.  In particular, take $\mathcal T$ to include the constant function, and choose the
components of a vector-valued $\TZ$ to extend the constant function to a basis of $\mathcal T$
(which is linearly independent on the support of $\chi$).  Then the $\xj$-dependent recognition
distributions can be written
\begin{equation}
  \fzxj(\Z|\xj) = \chi(\Z) e^{\etaxj^\top \TZ - \Phi(\etaxj)},
\end{equation}
with base measure expressed by the generalised function $\chi$, sufficient statistic function $t$
and log normaliser $\Phi(\eta)=\log\intdx[d\Z]\chi(\Z)e^{\eta^\top \TZ}$.  The observation
dependence is thus carried by the function $\etaj$, which maps observed values into the natural
parameter space of the family $\dom\Phi= \{\eta : \Phi(\eta) < \infty\}$.

We define an \emph{exponential-family RPM} as one in which all of the recognition model
distributions, as well as the prior on $\Z$, are expressed within the same exponential family, with
common base measure and sufficient statistics, such that, for all $j$, $\etaj : \setX_j \to \dom
\Phi$, and the prior has the form $\petaz(\Z) = \chi(\Z) e^{\eta_0^\top \TZ - \Phi(\eta_0)}$,
for parameter $\eta_0 \in \dom\Phi$.

In principle, any or all of the functions $\chi$, $\etaj$ and $t$ may be defined with learnable
parameters; $\Phi$ then follows from normalisation as above.  In practice, $\chi$ and $t$ are often
chosen as part of the model design, thus fixing the family (usually to one with tractable
normaliser); we will assume that any such fixed family is minimal.  Data-driven learning is then
restricted to the natural parameter functions $\etaxj$, and possibly the prior parameter $\eta_0$.

\section{Identifiability up to affine transformation}

This section develops our main result, giving conditions that guarantee that an exponential-family RPM is
identifiable up to affine transformations of the natural parameter space.

Given two log-normalisers $\Phi$ and $\Phi'$, we say that an affine map $h(\eta) = H\eta + \bar h$
is an \emph{affine equivalence} from $\Phi'$ to $\Phi$ on an open set $U \subseteq
\mathrm{dom}\,\Phi'$ if $h(U) \subseteq \mathrm{dom}\,\Phi$ and $\Phi(h(\eta)) - \Phi'(\eta)$ is an
affine function of $\eta$ on $U$.  When $\Phi' = \Phi$ we call $h$ an \emph{affine symmetry} of
$\Phi$ on $U$.

The following lemma shows that an affine equivalence on any open set extends to the entire domain,
and is determined by its (invertible) linear parts.  Thus, $h\inv$ is also an affine equivalence
from $\Phi$ to $\Phi'$ on $\interior\dom\Phi$ and we say that $\Phi$ and $\Phi'$ are \emph{affinely
equivalent}.

\begin{lemma}\label{lem:affine-extension}
  Let $(\chi, t, \Phi)$ and $(\chi', t', \Phi')$ be minimal exponential families with natural
  parameters in $\reals^d$, and let $h(\eta) = H\eta + \bar h$ be an affine equivalence from $\Phi'$
  to $\Phi$ on a non-empty open set $U$, with $\Phi(h(\eta)) - \Phi'(\eta) = c\tr\eta + C$ on $U$.
  Write $T_\# \tilde\chi$ for the push-forward under map $T$ of the measure defined by non-negative
  generalised function $\tilde\chi$, and let $\rho_{\bar h} = (H\tr t - c)_\# \lr[\big][]{\chi\, e^{\bar
      h\tr t}}$ and $\rho' = t'_\# \chi'$, both measures on $\reals^d$.  Then
  \begin{lemparts}
  \item\label{it:ext-invertible} $H$ is invertible;
  \item\label{it:ext-measure} $\rho_{\bar h} = e^{C} \rho'$;
  \item\label{it:ext-global} $h(\dom\Phi') = \dom\Phi$ with $\Phi(h(\eta)) - \Phi'(\eta) = c\tr\eta +
    C$ throughout, so $\Phi$ and $\Phi'$ are affinely equivalent;
  \item\label{it:ext-unique} if $\tilde h(\eta) = H\eta + \tilde{\bar h}$ is an affine equivalence from $\Phi'$ to
    $\Phi$ on some non-empty open set, with the same $H$ and $\Phi(\tilde h(\eta)) - \Phi'(\eta) =
    c\tr\eta + \tilde C$, then $\tilde{\bar h} = \bar h$ and $\tilde C = C$.
  \end{lemparts}
\end{lemma}
\begin{proof}
  As $U$ is open and contained in $\dom\Phi'$, it lies in $\interior\dom\Phi'$, where $\Phi'$ is
  strictly convex by minimality.  If $Hv = 0$ for some $v \ne 0$, then for $\eta$ and $\eta +
  \epsilon v$ in $U$ we would have $\Phi'(\eta + \epsilon v) - \Phi'(\eta) = - \epsilon\, c\tr v$,
  linear in $\epsilon$, contradicting strict convexity; this proves \ref{it:ext-invertible}.

  Exponentiating the affine relation on $U$ and writing out the log-normalisers gives
  \begin{equation*}
    \intdx[d\Z] \chi(\Z)\, e^{\bar h\tr\TZ}\, e^{\eta\tr (H\tr\TZ - c)}
    = e^{C} \intdx[d\Z] \chi'(\Z)\, e^{\eta\tr t'(\Z)}
    \qquad\text{for all } \eta \in U \,.
  \end{equation*}
  The two sides are the Laplace transforms of $\rho_{\bar h}$ and $e^{C}\rho'$ at $\eta$, and are
  finite and equal on the non-empty open set $U$.  By uniqueness of the Laplace transform
  \citep[equivalent to the completeness of full-rank exponential families; see][Theorem
    2.12]{brown:1986} the measures coincide, proving \ref{it:ext-measure}.  Identity of the measures
  ensures the Laplace transforms are equal at all $\eta \in \reals^d$, giving $\Phi(h(\eta)) =
  \Phi'(\eta) + c\tr\eta + C$, with both sides in $(-\infty, \infty]$ and finite precisely when
    $\eta \in \dom\Phi'$, so that $h(\dom\Phi') = \dom\Phi$; this is \ref{it:ext-global}.

  For \ref{it:ext-unique}, $\tilde h$ satisfies \ref{it:ext-measure} with the same right-hand side,
  so $\rho_{\bar h} e^{-C} = \rho_{\tilde{\bar h}} e^{-\tilde C}$.  Writing $\lambda = t_\# \chi$
  and $A(s) = H\tr s - c$, we have $\rho_{\bar h} = A_\# \lr[]{e^{\bar h\tr s}\lambda}$, and as $A$
  is an affine bijection $e^{\bar h\tr s - C} = e^{\tilde{\bar h}\tr s - \tilde C}$ for
  $\lambda$-almost every $s$; that is, $(\bar h - \tilde{\bar h})\tr s = C - \tilde C$ on the
  support of $\lambda$.  By minimality the components of $t$ and the constant function are linearly
  independent on the support of $\chi$, so $\lambda$ is not carried by any affine hyperplane, and
  $\bar h = \tilde{\bar h}$, $C = \tilde C$.
\end{proof}
\bigskip

We can now state our main theorem.

\begin{theorem}\label{thm:affine-ident}
  Let $\Pr$ and $\Pr'$ be exponential-family RPMs for the same observed variables $\X = \{\xj[1]
  \dots \xj[J]\}$ and the same marginals $\pxlim(\xj)$, built on minimal families $(\chi, t, \Phi)$
  and $(\chi', t', \Phi')$ with natural parameters in $\reals^d$ and $\reals^{d'}$ respectively,
  priors $\petaz$ and $\petaz[']$, and recognition natural-parameter functions $\etaj$ and $\etapj$.
  Write $\setS_j \subseteq \setX_j$ for the interior of $\mathrm{supp}\,\pxlim(\xj)$,
  $\setEta_j = \etaj(\setS_j)$ and $\setEta'_j = \etapj(\setS_j)$.  Assume:
  \begin{assumptions}
  \item\label{as:three} $J \ge 3$;
  \item\label{as:nonempty} for each $j$, $\setS_j$ is non-empty;
  \item\label{as:open} for each $j$, the maps $\etaj$ and $\etapj$ are continuous and open on
    $\setS_j$, and take values in the interiors of $\mathrm{dom}\,\Phi$ and
    $\mathrm{dom}\,\Phi'$ respectively.
  \end{assumptions}
  Then $\Pr(\X) = \Pr'(\X)$ implies that $d = d'$ and that $\Phi$ and $\Phi'$ are affinely
  equivalent, with an equivalence that maps the recognition parameters of $\Pr'$ to those
  of $\Pr$: that is, there exist an invertible $d \times d$ matrix $H$, vectors $\bar h, c \in
  \reals^d$ and a constant $C$ such that the affine map $h(\eta') = H\eta' + \bar h$ satisfies
  \begin{equation}\label{eq:thm-affine-normaliser}
    \Phi(h(\eta')) - \Phi'(\eta') = c\tr \eta' + C \qquad\text{for all } \eta' \in \dom\Phi' \,,
  \end{equation}
  and, for every $j$,
  \begin{equation}\label{eq:thm-affine-conclusion}
    \etaj = h \circ \etapj \;\text{ on } \setS_j \text{ and } \pxlim\text{-almost everywhere} \,.
  \end{equation}
\end{theorem}

\paragraph{Preliminaries.}
Since $\fzxj(\Z|\xj) = \chi(\Z) e^{\etaxj\tr\TZ - \Phi(\etaxj)}$, the factor $\chi$ cancels in
each ratio of \eqref{eq:rpm-conditional-factored}: $\fzj(\Z) = \chi(\Z) \tFzj(\Z)$ with
\begin{equation*}
  \tFzj(\Z) = \intdx[d\xj] \pxlim(\xj)\, e^{\etaxj\tr\TZ - \Phi(\etaxj)} \,,
\end{equation*}
which is positive (and finite, as required for \eqref{eq:rpm-conditional-factored} to be
well-defined) and depends on $\Z$ only through $\TZ$.  Integrating out $\Z$, the marginal of $\Pr$
on $\X$ is $\Pr(\X) = \prod_j \pxlim(\xj)\, W(\X)$ with
\begin{align*}
  W(\X)
  = \intdx[d\Z] \petaz(\Z) \prod_j \frac{e^{\etaxj\tr\TZ - \Phi(\etaxj)}}{\tFzj(\Z)}
  = \exp\lr(){\Phi_\nu\lr(){\textstyle\sum_j \etaxj} - \sum_j \Phi(\etaxj)} \,,
  \tageqn\label{eq:marginal-density}
\end{align*}
where
\begin{equation*}
  \Phi_\nu(\eta) = \log \intdx[d\Z] \nu(\Z)\, e^{\eta\tr\TZ} \,,
  \qquad
  \nu(\Z) = \frac{\petaz(\Z)}{\prod_j \tFzj(\Z)} \,,
\end{equation*}
is the log-normaliser of the exponential family with sufficient statistic $\TZ$ and base $\nu$.
Define $W'$, $\tFzj'$, $\nu'$ and $\Phi_{\nu'}$ in the same way for $\Pr'$.

\begin{lemma}\label{lem:tilted-normaliser}
  Let $\Pr$ be as in \cref{thm:affine-ident}, satisfying \ref{as:nonempty} and \ref{as:open}.  Then $\dom\Phi_\nu$ is
  convex and its interior contains the open set $\sum_j \setEta_j$.  Throughout the interior of
  $\dom\Phi_\nu$, the function $\Phi_\nu$ is real-analytic and strictly convex, its Hessian
  $\grad^2\Phi_\nu$ is positive definite, and its gradient $\grad\Phi_\nu$ is injective.
\end{lemma}
\begin{proof}
  The generalised function $\nu$ shares its support with $\petaz$, and hence with $\chi$, so the
  components of $\TZ$ remain affinely independent on the support of $\nu$ and the $\nu$-tilted
  exponential family is minimal.  Its domain $\dom\Phi_\nu$ is therefore convex, and on the interior
  of this domain $\Phi_\nu$ is real-analytic with Hessian $\grad^2\Phi_\nu$ equal to the covariance
  of $\TZ$ under the $\nu$-tilted distribution, which is positive definite by minimality; strict
  convexity and injectivity of $\grad\Phi_\nu$ follow.

  By \ref{as:open} the sums $\sum_j \etaxj$, for $\X \in \prod_j \setS_j$, range over the open set
  $\sum_j \setEta_j$, which is non-empty by \ref{as:nonempty}.  As $\Pr(\X)$ is normalised, $W(\X)$ is finite for
  $\prod_j\pxlim$-almost every $\X$.  Since $\setS_j \subseteq \mathrm{supp}\,\pxlim$, every
  non-empty open subset of $\prod_j \setS_j$ has positive $\prod_j\pxlim$-measure, so this
  full-measure set is dense in $\prod_j \setS_j$, and its image under the continuous open map
  $\X \mapsto \sum_j \etaxj$ is dense in $\sum_j \setEta_j$.  Thus $\dom\Phi_\nu$ contains a dense
  subset of the open set $\sum_j \setEta_j$, and so, being convex, the whole of it.  As $\sum_j \setEta_j$
  is open, it lies in the interior of $\dom\Phi_\nu$.
\end{proof}
The same conclusions hold for $\Phi_{\nu'}$ and $\sum_j \setEta'_j$.

Equality $\Pr(\X) = \Pr'(\X)$ means that $W(\X) = W'(\X)$ for $\prod_j\pxlim$-almost every $\X$.  By
\cref{lem:tilted-normaliser} and \ref{as:open}, $W$ and $W'$ are continuous on the open set $\prod_j
\setS_j$, and (as noted above) every non-empty open subset of $\prod_j\mathcal S_j$ has
positive measure under $\prod_j\pxlim$, so we have
\begin{align*}
  \Phi_\nu\lr(){\sum_j \etaxj}- \sum_j\Phi(\etaxj)
  &= 
  \Phi_{\nu'}\lr(){\sum_j \etapxj} - \sum_j\Phi'(\etapxj)
  \qquad \text{for every } \X \in \prod_j \setS_j \,.
  \tageqn\label{eq:ident-norm-equality}
\end{align*}

Injectivity of $\grad\Phi_\nu$ and $\grad\Phi_{\nu'}$ (\cref{lem:tilted-normaliser}) then implies
the following result.
\begin{lemma}\label{lem:sufficiency}
  Let $\Pr$ and $\Pr'$ be as in \cref{thm:affine-ident}, satisfying \ref{as:nonempty} and \ref{as:open} with $J \ge 2$,
  and suppose that $\Pr(\X) = \Pr'(\X)$.  Then for each $j$ and all $\xj, \tilde\x_j \in
  \setS_j$,
  \begin{equation*}
    \etapj(\xj) = \etapj(\tilde\x_j) \;\Longleftrightarrow\; \etaj(\xj) = \etaj(\tilde\x_j) \,.
  \end{equation*}
  Consequently $h_j(\etapxj) = \etaxj$ defines a bijection $h_j : \setEta'_j \to \setEta_j$ with $\etaj =
  h_j \circ \etapj$ on $\setS_j$, and $h_j$ is a homeomorphism.
\end{lemma}
\begin{proof}
  By the symmetry of the hypotheses it suffices to show that $\etapj(\xj) = \etapj(\tilde\x_j)$
  implies $\etaj(\xj) = \etaj(\tilde\x_j)$.  Write $a = \etaj(\xj)$ and $\tilde a =
  \etaj(\tilde\x_j)$.  By \eqref{eq:marginal-density} applied to $\Pr'$, $W'(\X)$ depends on $\xj$
  only through $\etapxj$, so $W'(\xj, \Xnotj) = W'(\tilde\x_j, \Xnotj)$ for every $\Xnotj \in
  \prod_{i \ne j} \setS_i$.  As $W = W'$ on $\prod_i \setS_i$, the same equality holds
  for $W$, and so by \eqref{eq:marginal-density} we have
  \begin{equation*}
    \Phi_\nu(a + s) - \Phi(a) = \Phi_\nu(\tilde a + s) - \Phi(\tilde a)
    \qquad \text{for all } s \in \setEtanotj = \sum_{i \ne j} \setEta_i \,.
  \end{equation*}
  As $J \ge 2$ and each $\setEta_i$ is open by \ref{as:open}, $\setEtanotj$ is a non-empty open set.
  Differentiating with respect to $s$ gives $\grad\Phi_\nu(a + s) = \grad\Phi_\nu(\tilde a + s)$,
  and injectivity of $\grad\Phi_\nu$ yields $a = \tilde a$.

  The equivalence shows that $h_j(\etapxj) = \etaxj$ is well-defined and injective on $\setEta'_j$, and it is
  surjective onto $\setEta_j$ by construction.  For open $V$, $h_j\inv(V) = \etapj\lr(){\etaj\inv(V)}$ is open
  in $\setEta'_j$, since $\etaj$ is continuous and $\etapj$ is open; the same argument with the roles of the two
  models exchanged shows that $h_j\inv$ is continuous, so $h_j$ is a homeomorphism.
\end{proof}
This result shows that $\etaxj$, by definition a sufficient statistic for $\Xnotj$
within the RPM, is in fact a minimal sufficient statistic under the conditions of
\cref{thm:affine-ident}.

\paragraph{Proof of \cref{thm:affine-ident}.}

Using the homeomorphisms $h_j: \setEta'_j \to \setEta_j,\,\, \etapxj \mapsto \etaxj$ of
\cref{lem:sufficiency}, consider corresponding tuples of natural parameters within the exponential
family RPMs $\Pr$ and $\Pr'$: $(\etaj[1], \dots, \etaj[J]) \in \prod_i \setEta_i$ and $(\etapj[1],
\dots, \etapj[J]) \in \prod_i \setEta'_i$, with $\etaj = h_j(\etapj)$ for each $j$.

The identity of \eqref{eq:ident-norm-equality} can then be restated as
\begin{align*}
  \Phi_\nu\lr(){\sum_j \etaj}- \sum_j\Phi(\etaj)
  &= 
  \Phi_{\nu'}\lr(){\sum_j \etapj} - \sum_j\Phi'(\etapj) 
  \qquad\text{for all }(\eta_1, \dots, \eta_J) \in \prod_i \setEta_i\,.
  \tageqn\label{eq:ident-norm-equality-eta}
\end{align*}
For each index $j$, define $\etanotj = \sum_{i\neq j} \etaj[i] \in \setEtanotj$ and
$\Psi_{\etanotj}(\etaj) = \Phi_\nu(\etaj + \etanotj) - \Phi(\etaj)$; $\setEtapnotj$, $\etapnotj \in
\setEtapnotj$, and $\Psi'_{\etapnotj}$ are defined by analogy.

\medskip
\emph{Equality of dimensions, and smoothness of $h_j$.}
As $\etanotj$ ranges over the open set $\setEtanotj$, $\grad\Phi_\nu(\etaj + \etanotj)$ ranges over the
image of an open set under a map with positive-definite Jacobian, which is open by the inverse function
theorem and so is not contained in any affine hyperplane.  We may therefore choose $\etanotj\nn[1],
\dots, \etanotj\nn[d]\in \setEtanotj$ such that the vectors $\grad\Psi_{\etanotj\nn[k]}(\etaj) =
\grad\Phi_\nu(\etaj + \etanotj\nn[k]) - \grad\Phi(\etaj)$, $k = 1, \dots, d$, are linearly independent.
The map $\Psi = (\Psi_{\etanotj\nn[1]}, \dots, \Psi_{\etanotj\nn[d]}) : \setEta_j \to \reals^d$ then has
invertible Jacobian at $\etaj$, so by the inverse function theorem it is a real-analytic diffeomorphism
from a neighbourhood $A$ of $\etaj$ onto an open set.  By continuity, $A$ also contains the image under
$h_j$ of some neighbourhood $B$ of $\etapj$.  Let $\bar\Psi'_{\etapnotj}(\etapj) =
\Psi'_{\etapnotj}(\etapj) + \sum_{i\neq j} (\Phi(\etaj[i]) - \Phi'(\etapj[i]))$ and $\bar\Psi' =
(\bar\Psi'_{\etanotj^{\prime(1)}}, \dots, \bar\Psi'_{\etanotj^{\prime(d)}})$.  Then, on $B$,
\begin{equation*}
  h_j = \Psi\inv \circ \bar\Psi' \,,
\end{equation*}
which is real-analytic.  This holds for all $\etaj$, implying that $h_j$ is real-analytic on $\setEta'_j$;
and exchanging the roles of the two models shows that $h_j\inv$ is real-analytic on $\setEta_j$.  Thus
$h_j$ is a diffeomorphism between non-empty open subsets of $\reals^{d'}$ and $\reals^d$.  By the
chain rule its Jacobian $H_j(\eta')$ and the Jacobian of $h_j\inv$ at $h_j(\eta')$ are mutually inverse,
so $d = d'$ and $H_j(\eta')$ is invertible for every $\eta' \in \setEta'_j$.

\medskip
\emph{Affine maps with common Jacobian.}  Now write $\sigma = \sum_k \eta_k$, $\sigma' = \sum_k \eta'_k$.
Differentiating \eqref{eq:ident-norm-equality-eta} with respect to $\eta'_j$ gives
\begin{equation*}
  H_j(\eta'_j)\tr \lr[\Big](){\grad\Phi_\nu(\sigma) - \grad\Phi(\eta_j)}
  = \grad\Phi_{\nu'}(\sigma') - \grad\Phi'(\eta'_j) \,.
\end{equation*}
Subtracting derivatives with respect to $\etapj[i]$ ($i\neq j$) eliminates the term
$\grad\Phi_{\nu'}(\sigma')$, and rearranging the difference gives
\begin{equation}\label{eq:ident-jacobian-condition}
  \lr(){H_i(\eta'_i) - H_j(\eta'_j)}\tr \grad\Phi_\nu(\sigma)
  = H_i(\eta'_i)\tr \grad\Phi(\eta_i) - \grad\Phi'(\eta'_i)
  - H_j(\eta'_j)\tr \grad\Phi(\eta_j) + \grad\Phi'(\eta'_j) \,.
\end{equation}
The right-hand side depends only on $\eta'_i$ and $\eta'_j$.  Hold these fixed and let the remaining
$\sum_{k\ne i, j} \eta_k$ vary over the open set $\sum_{k \ne i,j} \setEta_k$ (non-empty by
\ref{as:three}).  Then by \cref{lem:tilted-normaliser} and the inverse function theorem
$\grad\Phi_\nu(\sigma)$ ranges over an open subset of $\reals^d$.  The linear map $(H_i(\eta'_i) -
H_j(\eta'_j))\tr$ is thus constant on a non-empty open set, and so it vanishes.  Hence $H_i(\eta'_i)
= H_j(\eta'_j)$ for all $i \ne j$, $\eta'_i \in \setEta'_i$ and $\eta'_j \in \setEta'_j$.  It follows that
each $H_j$ is equal to a single invertible constant matrix $H$ (common to all $j$) on $\setEta'_j$.  As
$\setEta'_j$ is open, a constant Jacobian gives $h_j(\eta') = H\eta' + \bar h_j(\eta')$ on $\setEta'_j$,
where the offset $\bar h_j : \setEta'_j \to \reals^d$ is locally constant (constant on each connected
component of $\setEta'_j$).

\medskip
\emph{Local affine equivalences.}
The right-hand side of (\ref{eq:ident-jacobian-condition}) must also vanish for all values of $\etapj[i]$
and $\etapj$.  As it is the difference of independent expressions in $\etapj[i]$ and $\etapj$
respectively, this implies that each equals the same constant value $c$.  Thus,
\begin{equation}\label{eq:affine-equivalence-gradients}
  H\tr \grad\Phi\lr(){H\etapj + \bar h_j(\etapj)} - \grad\Phi'(\etapj)
    = \grad_{\etapj} \lr(){\Phi(H\etapj + \bar h_j(\etapj)) - \Phi'(\etapj)} = c\,,
\end{equation}
where the second equality holds because $\bar h_j$ is locally constant.
Integrating on each connected component of $\setEta'_j$,
\begin{equation}\label{eq:affine-equivalence}
  \Phi\lr(){H\etapj + \bar h_j(\etapj)} - \Phi'(\etapj) = c\tr\etapj + C_j(\etapj)
\end{equation}
on $\setEta'_j$, with $C_j : \setEta'_j \to \reals$ locally constant.  Thus on each component of each
$\setEta'_j$ the map $h_j$ is an affine equivalence from $\Phi'$ to $\Phi$, with common linear part $H$
and common linear term $c$.

\medskip
\emph{Common offsets and global affine equivalence.}
From the above, each $h_j$ is an affine equivalence from $\Phi'$ to $\Phi$ on each connected
component of $\setEta'_j$, all with the same linear parts $H$ and $c$.  By
\lemref{lem:affine-extension}{it:ext-unique} the offsets all coincide: $\bar h_j \equiv \bar h$ and
$C_j \equiv C$ for every $j$, for a single $\bar h \in \reals^d$ and constant $C$.  The $h_j$ are
therefore restrictions of one affine map $h(\eta') = H\eta' + \bar h$, which satisfies
\eqref{eq:thm-affine-conclusion} by \cref{lem:sufficiency}; and by
\lemref{lem:affine-extension}{it:ext-global}, $h(\dom\Phi') = \dom\Phi$ and
\eqref{eq:thm-affine-normaliser} holds throughout $\dom\Phi'$, so that $\Phi$ and $\Phi'$ are
affinely equivalent.

\medskip
\emph{Tilted equivalence.}
Substituting \eqref{eq:thm-affine-normaliser} and \eqref{eq:thm-affine-conclusion} into
\eqref{eq:ident-norm-equality-eta} gives
\begin{equation*}
  \Phi_\nu\lr(){H\sigma' + J\bar h} - \Phi_{\nu'}(\sigma') = c\tr\sigma' + JC
  \qquad\text{for all } \sigma' \in \textstyle\sum_j \setEta'_j \,.
\end{equation*}
The $\nu$- and $\nu'$-tilted families are minimal (see the proof of \cref{lem:tilted-normaliser}),
and by that lemma $\sum_j \setEta'_j$ is a non-empty open subset of $\dom\Phi_{\nu'}$, mapped into
$\sum_j \setEta_j \subseteq \dom\Phi_\nu$ by $\tilde h : \sigma' \mapsto H\sigma' + J\bar h$.  Thus
$\tilde h$ is an affine equivalence from $\Phi_{\nu'}$ to $\Phi_\nu$ with linear parts $H$ and $c$
and offsets $J\bar h$ and $JC$, and by \lemref{lem:affine-extension}{it:ext-global}
\begin{equation}\label{eq:tilted-equivalence}
  \Phi_\nu\lr(){\tilde h(\sigma')} - \Phi_{\nu'}(\sigma') = c\tr\sigma' + JC
  \qquad\text{for all } \sigma' \in \dom\Phi_{\nu'} \,,
\end{equation}
with $\tilde h(\dom\Phi_{\nu'}) = \dom\Phi_\nu$.

\medskip
\emph{Extension to almost every $\xj$.}
It remains to show that \eqref{eq:thm-affine-conclusion} holds for $\pxlim(\xj)$-almost every $\xj$,
whether or not $\xj \in \setS_j$.
Let $\setSstar_j$ be the set of $\xj$ for which $W(\xj,\Xnotj) = W'(\xj,\Xnotj)$ (both finite), for
$\prod_{k\ne j}\pxlim$-almost all $\Xnotj$.   By Fubini's theorem $\pxlim(\setSstar_j) = 1$.
Fix $\xj \in \setSstar_j$, not necessarily in $\setS_j$, and write $\etanotj = \sum_{k \ne j}
\etaj[k](\x_k)$ and $\etapnotj = \sum_{k \ne j} \etapj[k](\x_k)$.
As the equality holds with finite $\Phi_\nu$, for $\Xnotj$ dense in the preimage of $\setEtanotj$
(cf.\ proof of \cref{lem:tilted-normaliser}) convexity gives $\etaxj + \setEtanotj \subseteq
\interior\dom\Phi_\nu$, and likewise $\etapxj + \setEtapnotj \subseteq \interior\dom\Phi_{\nu'}$.
So, by continuity, $W(\xj, \cdot) = W'(\xj, \cdot)$ throughout $\prod_{k \ne j} \setS_k$.

By \eqref{eq:thm-affine-conclusion}, $\etanotj = H\etapnotj + (J-1)\bar h$ for all $\Xnotj \in
\prod_{k \ne j} \setS_k$; applying \eqref{eq:thm-affine-normaliser} to the extended domain of $W =
W'$ gives
\begin{equation*}
  \Phi_\nu\lr(){\etaxj + \etanotj} - \Phi_{\nu'}\lr(){\etapxj + \etapnotj}
  = \Phi(\etaxj) - \Phi'(\etapxj) + c\tr \etapnotj + (J-1)C
  \qquad \text{for all } \etapnotj \in \setEtapnotj \,.
\end{equation*}
Subtracting \eqref{eq:tilted-equivalence} at $\sigma' = \etapxj + \etapnotj$, and noting that
$\tilde h(\etapxj + \etapnotj) = h(\etapxj) + \etanotj$, gives
\begin{equation*}
  \Phi_\nu\lr(){\etaxj + \etanotj} - \Phi_\nu\lr(){h(\etapxj) + \etanotj}
  = \Phi(\etaxj) - \Phi'(\etapxj) - c\tr \etapxj - C
  \qquad\text{for all } \etanotj \in \setEtanotj \,,
\end{equation*}
with both arguments of $\Phi_\nu$ in $\interior\dom\Phi_\nu$.  The right-hand side does not depend
on $\etanotj$, which ranges over an open set, so $\grad\Phi_\nu(\etaxj + \etanotj) =
\grad\Phi_\nu(h(\etapxj) + \etanotj)$, and injectivity of $\grad\Phi_\nu$ gives $\etaxj =
h(\etapxj)$ for all $\xj\in\setSstar_j$.  \hfill $\square$

\bigskip

The affine equivalence $h$ established by \cref{thm:affine-ident} expresses a natural affine
symmetry between the exponential-family parametrisations, and identifiability of the natural
parameters up to such a symmetry carries over to the latent variable in the following sense.

\medskip
\begin{corollary}\label{cor:latent-ident}
  Under the conditions of \cref{thm:affine-ident}, and with $H$ and $c$ as defined there, the
  distribution of $\hat t(\Z) = H\tr\TZ - c$ under $\fzxj(\Z|\xj)$ equals the distribution of $t'(\Z)$ under
  $\fzxj'(\Z|\xj)$:
  \begin{equation}\label{eq:cor-latent-pushforward}
    \hat t_\# \fzxj(\cdot|\xj) = t'_\# \fzxj'(\cdot|\xj) \,,
  \end{equation}
  for every $j$, on $\setS_j$ and $\pxlim$-almost everywhere.
  The same holds for the posteriors $\Pr(\Z|\X)$ and $\Pr'(\Z|\X)$, on $\prod_j \setS_j$ and
  $\prod_j\pxlim$-almost everywhere.  Thus, the sufficient statistic $\TZ$ of the latent is identified in
  distribution up to the fixed affine map $t \mapsto H\tr t - c$.
\end{corollary}

\begin{proof}
  Following the notation of \cref{thm:affine-ident}, write $\eta = h(\eta')$ with $\eta' \in
  \dom\Phi'$.  We have $\eta\tr\TZ = {\eta'}\tr \hat t(\Z) + \bar h\tr\TZ + c\tr\eta'$, and so by
  \eqref{eq:thm-affine-normaliser}
  \begin{equation}\label{eq:cor-latent-density}
    \chi(\Z)\, e^{\eta\tr\TZ - \Phi(\eta)}
    = e^{-C - \Phi'(\eta')}\, e^{{\eta'}\tr \hat t(\Z)}\, \chi(\Z)\, e^{\bar h\tr\TZ} \,.
  \end{equation}
  Pushing forward under $\hat t$, in the notation of \cref{lem:affine-extension},
  \begin{equation}\label{eq:cor-latent-pushforward-eta}
    \hat t_\# \lr[\big][]{\chi\, e^{\eta\tr t - \Phi(\eta)}}
    = e^{-C - \Phi'(\eta')}\, e^{{\eta'}\tr s}\, \rho_{\bar h}(ds)
    = e^{-\Phi'(\eta')}\, e^{{\eta'}\tr s}\, \rho'(ds)
    = t'_\# \lr[\big][]{\chi'\, e^{{\eta'}\tr t' - \Phi'(\eta')}} \,,
  \end{equation}
  where the second equality is \lemref{lem:affine-extension}{it:ext-measure} applied to $h$ (on
  any non-empty open subset of $\dom\Phi'$), which gives $\rho_{\bar h} = e^{C}\rho'$.  Taking
  $\eta' = \etapxj$, so that $\eta = \etaxj$ by \eqref{eq:thm-affine-conclusion}, this is
  \eqref{eq:cor-latent-pushforward}.

  The posterior is proportional to the integrand in \eqref{eq:marginal-density}, so $\Pr(\Z|\X) =
  \nu(\Z)\, e^{\sigma\tr\TZ - \Phi_\nu(\sigma)}$ with $\sigma = \sum_j \etaxj$, and similarly for
  $\Pr'$ with $\sigma' = \sum_j \etapxj$; by \eqref{eq:thm-affine-conclusion}, $\sigma = H\sigma' +
  J\bar h = \tilde h(\sigma')$ for almost every $\X$, and for every $\X \in \prod_j \setS_j$.
  By \eqref{eq:tilted-equivalence}, $\tilde h$ is an affine equivalence from $\Phi_{\nu'}$ to
  $\Phi_\nu$ with linear parts $H$ and $c$ and offsets $J\bar h$ and $JC$, so
  \lemref{lem:affine-extension}{it:ext-measure} gives $\hat t_\# \lr[\big][]{\nu\, e^{J\bar h\tr t}} =
  e^{JC}\, t'_\# \nu'$.  The computation above, with $\nu$, $\Phi_\nu$, $\sigma$, $J\bar h$ and
  $JC$ in place of $\chi$, $\Phi$, $\eta$, $\bar h$ and $C$, then yields $\hat t_\# \Pr(\cdot|\X) =
  t'_\# \Pr'(\cdot|\X)$.
\end{proof}

\bigskip
The affine equivalence also carries to the prior parameter.

\medskip
\begin{corollary}\label{cor:prior-ident}
  Under the conditions of \cref{thm:affine-ident}, $\hat t_\# \petaz = t'_\# \petaz[']$ and
  $\eta_0 = h(\eta'_0)$.
\end{corollary}

\begin{proof}
  For $\pxlim(\xj)$-almost every $\xj$, \eqref{eq:cor-latent-density} with $\eta' = \etapxj$ and
  $\eta = \etaxj$ gives
  \begin{equation*}
    e^{\etaxj\tr\TZ - \Phi(\etaxj)} = e^{-C}\, e^{\bar h\tr\TZ}\, e^{\etapxj\tr \hat t(\Z) -
      \Phi'(\etapxj)} \,.
  \end{equation*}
  Integrating against $\pxlim(\xj)$ gives $\tFzj(\Z) = e^{-C}\, e^{\bar
  h\tr\TZ}\, G'_j(\hat t(\Z))$, where
  \begin{equation*}
    G'_j(s) = \intdx[d\xj] \pxlim(\xj)\, e^{\etapxj\tr s - \Phi'(\etapxj)}
    \qquad\text{so that}\qquad
    \tFzj'(\Z) = G'_j(t'(\Z)) \,.
  \end{equation*}
  Hence $\petaz = \nu \prod_j \tFzj = e^{-JC}\, \nu\, e^{J\bar h\tr t} \prod_j G'_j(\hat t)$, and
  pushing forward under $\hat t$ using $\hat t_\# \lr[\big][]{\nu\, e^{J\bar h\tr t}} = e^{JC}\,
  t'_\# \nu'$ from the proof of \cref{cor:latent-ident},
  \begin{equation*}
    \hat t_\# \petaz
    = \prod_j G'_j(s)\; t'_\#\nu'(ds)
    = t'_\# \lr[\Big][]{\nu' \prod_j G'_j(t')}
    = t'_\# \lr[\Big][]{\nu' \prod_j \tFzj'}
    = t'_\# \petaz['] \,.
  \end{equation*}

  Now $\eta_0 \in \dom\Phi = h(\dom\Phi')$ by \lemref{lem:affine-extension}{it:ext-global}, so
  $\eta_0 = h(\xi)$ for some $\xi \in \dom\Phi'$.  Then \eqref{eq:cor-latent-pushforward-eta}
  at $\eta' = \xi$ gives $\hat t_\# \petaz = \hat t_\# \lr[\big][]{\chi\, e^{h(\xi)\tr t - \Phi(h(\xi))}}
  = e^{\xi\tr s - \Phi'(\xi)}\, \rho'(ds)$.  Comparing with $t'_\# \petaz['] = e^{{\eta'_0}\tr s -
  \Phi'(\eta'_0)}\, \rho'(ds)$, we find $(\xi - \eta'_0)\tr s = \Phi'(\xi) - \Phi'(\eta'_0)$ for
  $\rho'$-almost every $s$.  Unless $\xi = \eta'_0$ this confines $\rho' = t'_\# \chi'$ to an
  affine hyperplane, contradicting minimality (as in the proof of
  \lemref{lem:affine-extension}{it:ext-unique}).  Thus $\eta_0 = h(\eta'_0)$.
\end{proof}

In particular, if the two RPMs are built on the same family with the same fixed prior, so that
$\Phi' = \Phi$ and $\eta'_0 = \eta_0$, then $h$ is an affine symmetry of $\Phi$ that fixes
$\eta_0$.

\bigskip
We close this section with three remarks on the scope of assumptions needed for
\cref{thm:affine-ident}.

\medskip
\begin{remark}[Openness on a subdomain]\label{rem:local-open}
  The openness of \ref{as:open} is needed only locally.  It suffices that, for each $j$, there is a
  non-empty open set $\setV_j \subseteq \setS_j$ on which $\etaj$ and $\etapj$ are continuous and
  open, with values in the interiors of $\dom\Phi$ and $\dom\Phi'$.
  The proof then goes through restricted to $\prod_j \setV_j$, establishing the affine equivalence
  $h$ on $\setV_j$, extended to all of $\dom\Phi'$ by \cref{lem:affine-extension}; the final step of
  the proof, which compares two values of $\xj$ with the other factors held fixed, then gives
  \eqref{eq:thm-affine-conclusion} on all of $\setS_j$ and almost everywhere, as stated.
\end{remark}

\bigskip
\begin{remark}[Factors without open images]\label{rem:regular-factors}
  Although we have assumed that every factor satisfies \ref{as:nonempty} and \ref{as:open} (or the
  version of \cref{rem:local-open}) itself, the key steps of the proof require only three effective
  mappings from $\X$ that are regular in that sense, with the condition that the corresponding
  $\prod_j \setV_j$ allow the output of any two to be held fixed while the third ranges over an open
  domain.
  It is possible for these three maps to be formed by the sum of more than one $\etaj$: for example,
  $d$ scalar observations whose images are curves with linearly independent tangents.
  The requirement for affine identifiability of the natural parameters is then that at least three
  such maps, on disjoint groups of observations, are available.

  However, two of the current conclusions may then need to be weakened.  First,
  \cref{lem:affine-extension} applies to an affine equivalence on an open region of the domain of a
  single $\Phi$.  Thus, unless at least one factor satisfies \cref{rem:local-open} itself, the
  global extension of the equivalence fails, as do conclusions that depend on it including affine
  mapping of the prior parameter.  The equivalence \eqref{eq:tilted-equivalence} between the tilted
  normalisers $\Phi_{\nu'}$ and $\Phi_\nu$ is unaffected, since these are compared on open sums of
  images, and so the posterior statement of \cref{cor:latent-ident} and the distributional statement
  of \cref{cor:prior-ident} survive.
  Second, the offset of a factor whose image has empty interior is determined only up to a possible
  shift that is invisible on that image, and so recognition factors in $\Pr$ and $\Pr'$ may disagree
  with respect to such shifts.
\end{remark}

\medskip
\begin{remark}[Base measures and the prior]\label{rem:base-measures}
  Whereas we defined an exponential-family RPM with a single shared family for recognition factors
  and prior, the proof allows a more general form.
  The sufficient statistics of the recognition factors must be embedded within a common vector $t$,
  since the argument rests on their natural parameters combining additively in the posterior;
  however, the natural parameters of one or more factors may be constant in some components of
  $t$ provided that the condition of \cref{rem:regular-factors} applies.
  Further, the factors may differ in minimal base measures $\chi_j$ and so log-normalisers $\Phi_j$:
  $\chi_j$ cancels in \eqref{eq:rpm-conditional-factored}, and the proof goes through with $\Phi_j$
  and $\Phi'_j$ in place of $\Phi$ and $\Phi'$, except that equality of offsets applies only within
  a single family.
  Thus, the conclusion becomes a family of affine equivalences $h_j(\eta') = H\eta' + \bar h_j$ with
  common $H$ and $c$.  The factor-specific offsets $\bar h_j$ reflect only the convention that
  fixes the origin of the natural parameters within each family.  The latent-level map of \cref{cor:latent-ident} is common
  to all factors, and its conclusions are unaffected.

  The constraint on the prior may be weakened still further.  It enters the proof only through the
  base $\nu = \petaz/\prod_j \tFzj$ of the tilted family, and all that is needed is for this family
  to be minimal; that is, that the components of $t$ and the constant function are linearly
  independent on $\mathrm{supp}\,\petaz$ (and $\mathrm{supp}\,\petaz \subseteq
  \mathrm{supp}\,\chi_j$, which must hold anyway for the ratios in
  \eqref{eq:rpm-conditional-factored} to be defined).
  Thus $\petaz$ need not belong to the recognition family, nor to any exponential family:
  \cref{thm:affine-ident}, \cref{cor:latent-ident} and the distributional conclusion of
  \cref{cor:prior-ident} hold for any such prior.  Only the affine transform $\eta_0 = h(\eta'_0)$
  requires the prior to lie in the same family as the recognition factors (or, with factor-specific
  base measures, in the family of some factor $j$, with transformation by $h_j$).
\end{remark}

\section{Gaussian special case}

Consider a (jointly) Gaussian-latent RPM, with latents $\Z$ concatenated into a single vector $\z
\in \reals^k$.  It is convenient to represent the sufficient statistic as $t(\z) = (\z, -\half
\z\z\tr)$, and natural parameter as $\eta = (\gamma, \Gamma)$, with $\gamma \in \reals^k$ and
$\Gamma$ a symmetric $k \times k$ matrix; the symmetric matrices in these expressions are
interpreted as representing their $k(k+1)/2$ distinct entries.  With this convention, we define
$\angles{(\gamma,\Gamma),(\upsilon,\Upsilon)} = \gamma\tr\upsilon + \trace{\Gamma\Upsilon}$ (in
particular $\angles{\eta, t(\z)} = \gamma\tr\z - \half \z\tr\Gamma\z$) and the family is defined with
Lebesgue base measure $\chi\equiv1$ on $\reals^d$ where $d = k(k+3)/2$; it is minimal, as the
functions $1$, $z_i$ and $z_i z_j$ ($i \le j$) are linearly independent on $\reals^k$.  The
log-normaliser is
\begin{equation*}
  \Phi(\gamma,\Gamma) = \half \lr(){\gamma\tr\Gamma\inv\gamma - \log\det\Gamma + k \log 2\pi} \,,
\end{equation*}
with $\dom\Phi = \{(\gamma,\Gamma) : \Gamma \succ 0\}$, an open set, and the parameter
$(\gamma,\Gamma)$ corresponds to the distribution $\normal{\Gamma\inv\gamma}{\Gamma\inv}$.

Any invertible affine change of variable $\z \mapsto A\z + b$ in $\reals^k$ preserves the Gaussian
family, and so induces an affine symmetry of $\Phi$.  The following proposition shows that all
affine equivalences of \cref{thm:affine-ident} are of this form.

\begin{proposition}\label{prop:gaussian-symmetries}
  Let $\Pr$ and $\Pr'$ be Gaussian-latent RPMs satisfying the conditions of
  \cref{thm:affine-ident} with $\Pr(\X) = \Pr'(\X)$, and let $h(\eta) = H\eta + \bar h$ be the
  affine equivalence of the theorem.  Then there are an invertible $A \in \reals^{k\times k}$ and
  $b \in \reals^k$ such that $\bar h = 0$ and
  \begin{equation}\label{eq:gaussian-symmetry}
    h : (\gamma', \Gamma') \mapsto \lr(){A\tr(\gamma' - \Gamma' b),\; A\tr \Gamma' A} \,,
  \end{equation}
  with
  \begin{equation}\label{eq:gaussian-symmetry-normaliser}
    \Phi(h(\gamma',\Gamma')) - \Phi(\gamma',\Gamma')
    = -b\tr\gamma' + \half b\tr\Gamma' b - \log|\detrm A| \,.
  \end{equation}
  If $\z'$ has parameter $\eta'$ then $\z = A\inv(\z' - b)$ has parameter $h(\eta')$;
  equivalently, the map $\hat t$ of \cref{cor:latent-ident} is $\hat t(\z) = t(A\z + b)$.
\end{proposition}

\begin{proof}
  Since $\Phi' = \Phi$ and $t' = t$, \cref{cor:latent-ident} states that if $\z'$ has parameter
  $\etapxj$ for some $\xj \in \setS_j$, and $\z$ has parameter $\etaxj = h(\etapxj)$,
  then
  \begin{equation}\label{eq:gaussian-dist}
    \hat t(\z) = H\tr t(\z) - c \overset{d}{=} t(\z') \,.
  \end{equation}
  Write $\hat t(\z) = (\hat t_1(\z), \hat t_2(\z))$.  Each component is an affine function of $(\z,
  -\half \z\z\tr)$, and so a polynomial of degree at most $2$ in $\z$.  As a Gaussian sufficient
  statistic, $\hat t$ is confined to the surface $\hat t_2 = -\half \hat t_1 \hat t_1\tr$.  Now, if
  $\hat t_1$ had non-zero dependence on $-\half\z\z\tr$ then $\hat t_2$ would be quartic in $\z$,
  contradicting affineness; thus $\hat t_1$ must be affine in $\z$ alone.  Write $\hat t_1 = A\z +
  b$; then $\hat t(\z) = t(A\z + b)$.
  By \eqref{eq:gaussian-dist} and injectivity of $t$,  $A\z + b \overset{d}{=} \z'$, whose law
  is a non-degenerate Gaussian, so $A$ is invertible.

  Expanding
  \begin{equation*}
    t(A\z + b)
    = \lr(){A\z + b,\; -\half A\z\z\tr A\tr - \half(A\z b\tr + b\z\tr A\tr) - \half bb\tr}
  \end{equation*}
  and pairing with $\eta' = (\gamma',\Gamma')$ gives ${\eta'}\tr t(A\z + b) = h_{A,b}(\eta')\tr
  t(\z) - c_{A,b}\tr\eta'$, where $h_{A,b}$ denotes the linear map in \eqref{eq:gaussian-symmetry}
  and $c_{A,b}\tr\eta' = -b\tr\gamma' + \half b\tr\Gamma' b$.  On the other hand, ${\eta'}\tr
  \hat t(\z) = (H\eta')\tr t(\z) - c\tr\eta'$.  As $\hat t(\z) = t(A\z + b)$, and the values
  $t(\z)$ affinely span $\reals^d$ (by minimality), comparing the two expressions gives $H =
  h_{A,b}$ and $c = c_{A,b}$.

  Direct substitution shows that $h_{A,b}$ is itself an affine symmetry with these linear parts:
  writing $(\gamma, \Gamma) = h_{A,b}(\gamma',\Gamma')$, we have $\gamma\tr\Gamma\inv\gamma =
  (\gamma' - \Gamma' b)\tr{\Gamma'}\inv(\gamma' - \Gamma' b)$ and $\log\det\Gamma =
  \log\det{\Gamma'} + 2\log|\detrm A|$, so that $\Phi(h_{A,b}(\eta')) - \Phi(\eta') =
  c_{A,b}\tr\eta' - \log|\detrm A|$.  By \lemref{lem:affine-extension}{it:ext-unique}, $h$ has the
  same offsets as $h_{A,b}$: $\bar h = 0$ and $C = -\log|\detrm A|$, giving
  \eqref{eq:gaussian-symmetry} and \eqref{eq:gaussian-symmetry-normaliser}.  Finally,
  $h(\eta')\tr t(\z) = {\eta'}\tr \hat t(\z) + c\tr\eta' = {\eta'}\tr t(A\z + b) + c\tr\eta'$, so
  the density with parameter $h(\eta')$ is proportional to $e^{{\eta'}\tr t(A\z + b)}$: if $\z'$
  has parameter $\eta'$ then $\z = A\inv(\z' - b)$ has parameter $h(\eta')$.
\end{proof}

Thus the latent of a Gaussian RPM is identified up to an invertible affine transformation: as $t$
is injective, \cref{cor:latent-ident} states that if $\z \sim \fzxj(\cdot|\xj)$ and $\z' \sim
\fzxj'(\cdot|\xj)$ then $A\z + b \overset{d}{=} \z'$, and likewise for the posteriors.  If in addition the prior is
fixed to $\normal{0}{I}$ in both models, so that $\eta_0 = \eta'_0 = (0, I)$, then
\cref{cor:prior-ident} gives $h(0, I) = (-A\tr b,
A\tr A) = (0, I)$, so $b = 0$ and $A$ is orthogonal: the latent is then identified up to an
orthogonal transformation.

\section{Discussion}

This note establishes conditions sufficient to ensure the identifiability of the basic RPM
architecture, an analogue to nonlinear generative factor models, in which the distributions of
multiple observed variables are coupled solely through their dependence on one or more latents.
The structural constraint of the model is that the recognition distribution for each observation
must lie in an exponential family that is minimal with respect to a common finite-dimensional
sufficient statistic.
The model structure is otherwise general: the link between observation and recognition parameter can
be an arbitrary continuous function, and no constraint is placed on the dimension of observations,
nor variability that is independent of the latent.
Then, provided three or more observed variables have sufficient variation to induce an open image
within the space of recognition natural parameters, the model is identifiable: this includes the
latent dimension, the exponential family log-normalisers (up to an affine transformation of the
natural parameter), the natural parameter functions (up to the same affine transformation), and the
sufficient statistics (in distribution under the prior, up to a related affine transformation).
Only three observations need satisfy the regularity conditions; any more may be discrete or
otherwise degenerate, at the cost of a residual shift in their recognition parameters that leaves
posterior and marginal unchanged.
The recognition factors may use different base measures, and the prior need not lie in the family at
all except for identification of its parameter.

The identifiability conditions for the RPM are similar in spirit to those described by
\citet{allman+al:2009} for categorical latents: $J\ge3$, and observations are informative enough
about the latents.
As such, the current results may be seen as extending that case to general exponential family
latents and continuous observations (which \citeauthor{allman+al:2009} handle by discretisation;
cf.\ the nonparametric treatment of \citealt{hall+zhou:2003} and \citealt{hall+al:2005}).
Indeed, as the categorical is an exponential family model, the categorical latent case is included
within the RPM results.
However, the quite different proof strategy leads to a different criterion for informativeness from
the summed Kruskal-rank criterion in the tabular case.

The affine equivalence class of \cref{thm:affine-ident} is exactly the reparametrisation freedom of
a minimal exponential family, and so the model is identified up to its intrinsic symmetries.
In the particular case of Gaussian latents, the symmetry corresponds to an invertible affine map of
the latent itself, and an orthogonal map when the prior is fixed (\cref{prop:gaussian-symmetries}),
recovering the result used by \citet{hromadka+al:2026:icml}.
The affine nature of the equivalence is shared with that of the iVAE
\citep{khemakhem+al:2020:aistats}, but without the injective constraints on the latent-observation
mapping (with at most additive noise of fixed distribution), factorial assumption or need for a
separate auxiliary variable.

Whereas other models of the nonlinear ICA type that rely on two conditionally independent views of
the latents ensure identifiability only up to a block-wise bijection
\citetext{\citealp{vonkugelgen+al:2021:neurips,lyu+al:2022:iclr,daunhawer+al:2023:iclr}; see also
  \citealp{yao+al:2024:iclr} for arbitrary numbers of views}, the present result
shows that a third conditionally independent view, together with the exponential-family recognition
structure, sharpens this to an affine class (cf.\ the affine class obtained from paired views under a
parametric latent conditional by \citealt{zimmermann+al:2021:icml}).  This echoes the two-versus-three dichotomy of \citet{hall+zhou:2003} for
finite mixtures.

The result suggests that learning within RPM-based structures may provide a basis for an agent to
build a representation of its environment that is fixed, up to intrinsic symmetries, by the sensory
data alone: three or more conditionally independent sensory streams, each coupled to the latent
through a flexible recognition map, suffice to determine both the form of the latent representation
and the parameters of inference, without any model of how the sensory signals themselves are
generated.

\subsection*{Acknowledgements}

This work was supported by grants from the Gatsby Charitable Foundation (GAT3850, GAT4058) and the
Simons Foundation (SCGB543039).  Thanks are due to Samo Hromadka, Lior Fox, Kai Biegun and Peter
Orbanz for helpful discussion.  LLM-based agents (Claude Fable 5.1 and ChatGPT 6.3 Astra) were used
to review and adjust some technical elements of the paper.

\bibliographystyle{apalike} 
\bibliography{rpm-ident-refs}

\end{document}